\documentclass[conference]{IEEEtran}
\usepackage{times}

\usepackage[numbers]{natbib}
\usepackage{multicol}
\usepackage[bookmarks=true]{hyperref}
\usepackage{amsmath,amssymb,amsfonts}
\usepackage{xcolor}

\usepackage{graphicx}
\usepackage{capt-of}
\IEEEoverridecommandlockouts

\usepackage{booktabs}
\usepackage{algorithm}
\usepackage{algpseudocode}
\usepackage{multirow}

\usepackage{fontawesome5}
\newcommand{\calS}{\mathcal S}

\newcommand{\calA}{\mathcal A}
\newcommand{\calR}{\mathcal R}
\newcommand{\calF}{\mathcal F}

\newcommand{\arrivalT}{\tau_{\rm{\calR}}}
\newcommand{\failureT}{\tau_{\rm{\calF}}}

\newcommand{\stand}{\pi_{\rm{stand}}}
\newcommand{\res}{\pi_\theta}

\newcommand{\ttc}{T}
\newcommand{\obsC}{o^{\rm c}}
\newcommand{\qbase}{q^{\rm base}}

\definecolor{glovered}{RGB}{160,16,24}

\begin{document}

%%%%%%%%%%%%%%%%%%%%%%%%%%%%%%%%%%%%%%%%%%%%%%%%%%%%%%%%%%%%%%%
\title{Vision-Based Punch Evasion and Rapid Stance Recovery for Humanoid Boxing Defense}

%%%%%%%%%%%%%%%%%%%%%%%%%%%%%%%%%%%%%%%%%%%%%%%%%%%%%%%%%%%%%%%
\author{%
  \authorblockN{Kai S. Yun, Andrea Goertzen, Zeyang Li, Sunbochen Tang, Navid Azizan}%
  \authorblockA{Massachusetts Institute of Technology\\{\color{glovered}\raisebox{-0.25em}{\includegraphics[height=1em]{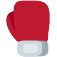}}\ \texttt{\url{https://azizanlab.github.io/humanoid-boxing-defense/}}}}%
}
%%%%%%%%%%%%%%%%%%%%%%%%%%%%%%%%%%%%%%%%%%%%%%%%%%%%%%%%%%%%%%%

\IEEEaftertitletext{%
    \begin{minipage}{\textwidth}
        \centering
        \includegraphics[
            width=\textwidth
        ]{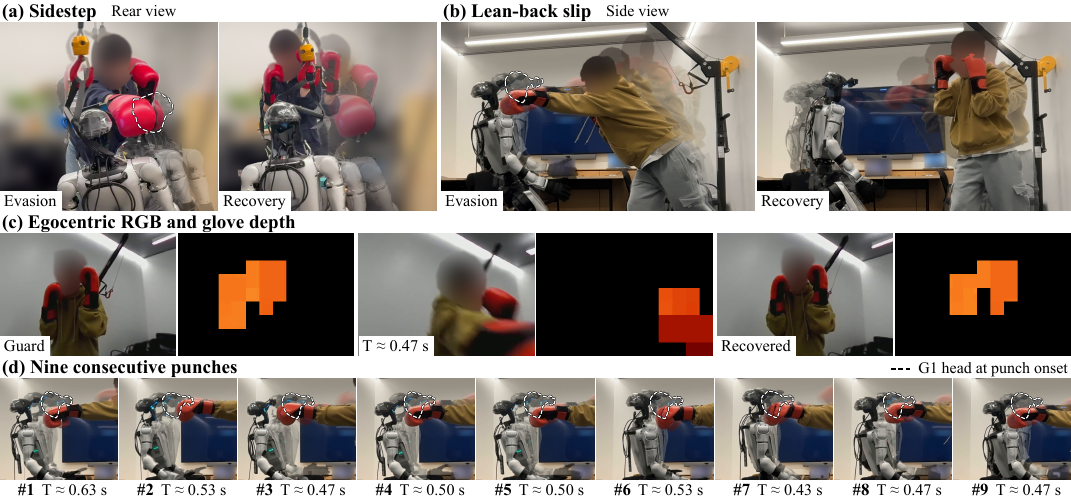}
        \vspace{-2em}
        \captionof{figure}{
        Using our end-to-end visuomotor policy, the humanoid evades punches by (a) sidestepping or (b) leaning back, then promptly regains its stance. Later poses are more opaque.
        (c) For the slip in (b), we show RGB and depth at guard, punch, and recovery. Glove depth is the policy's only exteroceptive input. 
        (d) Nine consecutive punches through full extension. $\ttc$ estimates time from punch onset to first glove overlap with the initial head silhouette (dashed).
        }
        \label{fig:overview}
    \end{minipage}%
    \vspace{1em}%
}

\maketitle

\begin{abstract}
Humanoids have achieved highly agile whole-body movements by tracking human reference motions, yet reacting effectively to rapidly approaching threats remains a critical challenge.
Boxing defense is a demanding instance of this challenge, as a humanoid must evade a punch within roughly half a second and then quickly return to a balanced stance, ready for the next attack.
These two requirements are tightly coupled, since the evasive motion affects how quickly the robot can recover.
Existing approaches often draw on human motion priors that may not favor responses suited to the robot's dynamics. 
Moreover, optimizing evasion without accounting for subsequent recovery can also leave the robot slow to reset.
In this paper, we formulate the complete dodge-and-recover maneuver as a single reach-avoid problem.
We train a reinforcement learning policy to maximize the safe-arrival value, which credits only trajectories that reach a stable stance without prior failure and favors earlier recovery.
Our end-to-end visuomotor policy, trained without reference motions, maps proprioception and egocentric glove depth to whole-body joint targets and is trained with a curriculum that progressively shortens punch time-to-contact.
In simulation, the policy evades and recovers from $96.8$\% of jabs, crosses, and hooks, outperforming motion-prior and penalty-based baselines in both success rate and recovery speed.
Deployed zero-shot on a Unitree G1, it evades and recovers from $76$\% of punches thrown by human participants, with time-to-contact as short as $0.37$~s.
\end{abstract}

\IEEEpeerreviewmaketitle

%%%%%%%%%%%%%%%%%%%%%%%%%%%%%%%%%%%%%%%%%%%%%%%%%%%%%%%%%%%%%%%
%%%%%%%%%%%%%%%%%%%%%%%%%%%%%%%%%%%%%%%%%%%%%%%%%%%%%%%%%%%%%%%
%%%%%%%%%%%%%%%%%%%%%%%%%%%%%%%%%%%%%%%%%%%%%%%%%%%%%%%%%%%%%%%
\section{Introduction}\label{sec:introduction}
A boxer who evades a punch has done only half the job.
The boxer must quickly return to a balanced stance, ready to defend or strike again~\cite{englandboxing_handbook}.
A dodge that ends off-balance is vulnerable to the next punch, and regaining balance does not compensate for an earlier hit.
For a humanoid robot, this dodge-and-recover maneuver is a demanding test of reactive agility: the humanoid must perceive an incoming punch with onboard vision, produce a whole-body response within roughly half a second, and rapidly settle again without falling or exceeding its mechanical limits.

Humanoid learning has achieved remarkably agile whole-body motion, thanks to advances in motion retargeting and tracking algorithms~\cite{he2024omnih2o,ji2024exbody2,he2025asap,xie2025kungfubot}. 
However, since the reference motion is specified in advance, tracking alone does not endow the robot with the ability to react effectively to a rapidly approaching threat. 
Recent approaches address task adaptation~\cite{liao2026beyondmimic,werner2026tasknpointteachhumanoidhit}, autonomous boxing~\cite{yin2026robostriker}, and whole-body evasion including dodgeball~\cite{li2026barebodyawarereflexiveevasion,yang2026pacman,zhang2026humanoiddodgeballlearningfast}, but they continue to build the response from human motion priors.
Moreover, recovery is typically handled apart from evasion, either by a separate controller~\cite{rebot,he2024agile} or through additional reward terms~\cite{zhang2026humanoiddodgeballlearningfast, tian2026learningagilehumanoiddodgeball}. 
In boxing defense, however, the choice of evasive motion influences how quickly the robot can recover to a stable stance, so recovery should influence that choice. 
For example, it may favor a sidestep where a short lean-back would clear the punch and restore the stance sooner.
Deferring recovery to another controller means the evasive motion is chosen without regard to whether it ends in a state from which the robot can quickly reset, when that rapid recovery is the purpose of an effective boxing defense.

Our key insight is that evasion and recovery should be learned as a single task, defined only by its outcome. 
Specifically, the task is a reach-avoid problem~\cite{bansal2017hamilton,margellos2011hamilton}, in which the robot must reach a stable stance after the attack while avoiding being hit, falling, or violating its mechanical limits. 
We train a reinforcement learning (RL) policy to maximize the safe-arrival value~\cite{ps2rl,summers2010verification}, which credits only a recovery completed without prior failure and prefers earlier recovery. 
This objective contains no reference motion, no reward for extra clearance, and no shaping toward any specific pose, so the entire whole-body motion emerges from whether and how quickly the robot recovers safely after a successful evasion. 

We learn an end-to-end visuomotor policy that maps proprioception and the depth of the two boxing gloves directly to whole-body joint targets. 
Trained entirely in simulation, the policy evades and recovers from $96.8$\% of simulated jabs, crosses, and hooks, with no falls, self-collision, or joint-limit violations.
Baselines built on motion priors or failure penalties never complete the full dodge-and-recover maneuver on their own, and even when a standing controller takes over after the punch, they struggle to recover.

Deployed zero-shot on Unitree G1 hardware, our policy handles consecutive punches thrown by human participants (Fig.~\ref{fig:overview}), running continuously without resets or cues, against punches with time-to-contact (TTC) shorter than the ones seen during training, as low as $0.37$~s.
To relate these trials to simulation, we replay the TTCs measured on hardware in simulation, where the policy's success rate ($75.9$\%) is nearly identical to the one observed on hardware ($76.0$\%).
During continuous hardware operation, the robot maintains its stance through body feints and initiates evasive motion only as a glove approaches, demonstrating a truly vision-driven response rather than a preemptive dodge.

Our contributions are as follows:
\begin{itemize}
    \item We formulate humanoid punch evasion and rapid stance recovery as a safe-arrival task that credits only completed recovery without prior failure and favors earlier completion (Sec.~\ref{sec:boxing}).
    \item We develop a whole-body visuomotor policy learning framework using egocentric glove depth, safe-arrival outcomes, and a boxing-inspired curriculum, without reference defensive motions (Sec.~\ref{sec:sav}).
    \item We show higher dodge-and-recovery rates and faster stance recovery than the baselines in simulation (Sec.~\ref{sec:sim}).
    \item We demonstrate zero-shot hardware deployment against punches with TTCs down to $0.37$~s, with visually reactive behavior during continuous operation and comparable success rates in hardware-matched simulation (Sec.~\ref{sec:hard}).
\end{itemize}

%%%%%%%%%%%%%%%%%%%%%%%%%%%%%%%%%%%%%%%%%%%%%%%%%%%%%%%%%%%%%%%
%%%%%%%%%%%%%%%%%%%%%%%%%%%%%%%%%%%%%%%%%%%%%%%%%%%%%%%%%%%%%%%
%%%%%%%%%%%%%%%%%%%%%%%%%%%%%%%%%%%%%%%%%%%%%%%%%%%%%%%%%%%%%%%
\section{Humanoid Punch Evasion and Stance Recovery}\label{sec:boxing}
\begin{figure*}[ht]
    \centering
    \includegraphics[width=\textwidth, height=0.3\textwidth]{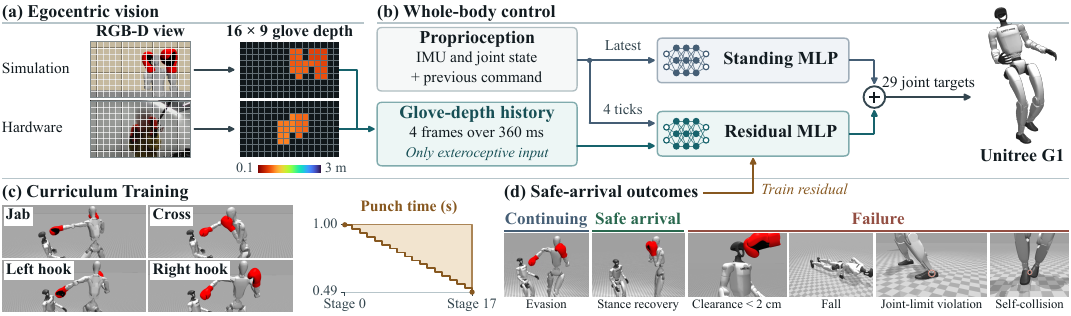}
    \vspace{-1.5em}
    \caption{\textbf{Framework overview}.
    Our end-to-end visuomotor policy uses (a) glove depth as its only visual input and (b) a residual MLP to adjust standing-policy joint targets. 
    Training (c) introduces progressively faster punches across four punch types and (d) rewards safe evasion followed by stance recovery.}
    \label{fig:framework}
\end{figure*}

We consider a defensive maneuver in which the humanoid dodges an incoming punch within a short response time, and promptly recovers to a settled stance.
Throughout the maneuver, the humanoid must remain within its mechanical safety constraints, and recovery counts only after the attack has finished, including boxing glove retraction. 
The evasive motion is not prescribed, and the humanoid may recover at a different horizontal position and heading. 

\subsection{Task State and Policy Interface}\label{subsec:state_obs}
The humanoid robot is a Unitree G1 with 29 actuated joints and a head-mounted camera. 
At step $t$, the policy issues joint-position targets, $a_t= \res(o_t)  \in\mathcal A$, where $\mathcal A=[\underline q,\overline q]\subset\mathbb R^{29}$ is the configured range of admissible commands in radians. 
Let $s_t\in\calS$ denote the full environment state, including the configurations and velocities of the humanoid and the prescribed punch.

The policy does not receive this full state.
Its observation $o_t$ contains only signals attainable from onboard sensing to ensure deployability.
It stacks recent histories of proprioceptive measurements (pelvis angular velocity $\omega_t$, projected gravity $g_t$, and joint positions $q_t$ and velocities $\dot q_t$), glove-depth grids from the egocentric camera $D_t$, and previously issued joint commands. 
Glove depth is the policy’s only exteroceptive input. 
True glove poses, velocities, and punch-phase information are not supplied to the policy.

\subsection{Safety and Completed Stance Recovery}
For a successful dodge-and-recover maneuver in boxing, the humanoid must evade incoming punches without falling or violating its mechanical constraints. 
We encode these requirements through a safe set and a completed stance recovery set.

Let $z_{\mathrm{pel}}(s)$ be pelvis height, $q(s)$ the joint positions, and $n_{\mathrm{self}}(s)$ the number of detected self-collisions among the humanoid links.
Let $d(s)$ denote the minimum signed surface clearance between the humanoid's head and the attacker's left and right gloves.
The safe set is
\begin{align}\label{eq:safe_set}
    \mathcal S_{\mathrm{safe}}=\left\{s\in\mathcal S\;\middle|\;
    \begin{aligned}
        &z_{\mathrm{pel}}(s)\ge z_{\min}, &\text{\small(Fall avoidance)}\\
        &\underline q\le q(s)\le\overline q, &\text{\small(Joint limits)}\\
        &n_{\mathrm{self}}(s)=0, &\text{\small(No self-collision)}\\
        &d(s)\ge d_{\min} &\text{\small(Punch evasion)}
    \end{aligned}\right\},
\end{align}
where $z_{\min}=0.55\,\mathrm{m}$ and $d_{\min}=0.02\,\mathrm{m}$.
Thus, safety requires sufficient pelvis height, joint-limit compliance, no detected self-collision, and head clearance from both gloves. 
The failure set is $\mathcal F=\mathcal S\setminus\mathcal S_{\mathrm{safe}}$.

In boxing, defense is only complete once the humanoid promptly recovers its stance after evasion to remain ready for the next punch.
To measure stance recovery, we use the quadratic measure $E_{\mathrm{st}}(s)=e(s)^\top P e(s),$ where $P\succ0$ is the discrete-time LQR Riccati matrix for a reduced standing model. 
The error $e(s)$ measures deviation from a standing equilibrium while excluding horizontal position and global yaw from the configuration error. 
This permits recovery at a new planar location and heading.

However, a low stance error before or during a punch does not constitute completed defense. 
Thus, we let $b_{\mathrm{ret}}(s)\in\{0,1\}$ indicate that the prescribed attack has finished, including its full retraction. 
We define the recovery set by
\begin{equation}\label{eq:arrival_set}
    \calR=\left\{s\in\calS_{\mathrm{safe}}\;\middle|\;
    b_{\mathrm{ret}}(s)=1,\quad E_{\mathrm{st}}(s)\le\varepsilon_{\rm{rec}}\right\},
\end{equation}
with $\varepsilon_{\rm{rec}}=50$ defining a nontrivial region around the standing equilibrium, with Monte Carlo tests supporting it as an operational criterion for stable stance.
The return condition $b_{\mathrm{ret}}(s)$ prevents an initially standing robot, or one that regains its stance while the punch remains active, from being counted as having completed the recovery. 
The completion flag is absent from the policy observation $o_t$. 
Recovery is recorded at the first entry into $\calR$, without a dwell-time requirement.

\subsection{Safe-Arrival Formulation for Punch Evasion and Recovery}
The safe-arrival formulation~\cite{ps2rl} naturally combines safety~\eqref{eq:safe_set} and rapid stance recovery~\eqref{eq:arrival_set}: arrive at $\calR$ before entering $\calF$, with earlier recovery preferred.
Define the first-arrival time as $\arrivalT = \inf\{ t\ge0: s_t\in \calR \}$ and the first-failure time as $\failureT = \inf \{t\ge0: s_t\in\calF\}$, with the convention $\inf\varnothing=\infty$. 
For a deterministic policy $\pi$ using the observation $o_t$ defined in Sec.~\ref{subsec:state_obs}, its safe-arrival value is
\begin{equation}\label{eq:nominal_sav}
    Q_{\mathrm{SA}}^\pi(s,a) =\mathbb E_{s,a}^\pi \left[\gamma^{\tau_{\calR}} \mathbf1_{\{\tau_{\calR}<\tau_{\calF} ,\tau_{\calR}<\infty\}}\right],
\end{equation}
where $\gamma\in(0,1)$ is the discount factor. 
A trajectory that reaches $\calR$ safely after $N$ steps contributes $\gamma^N$, and one that fails first or never arrives contributes zero. 
This indicator-based value credits only completed recovery without prior failure, with earlier successful recovery receiving a larger contribution, making it a natural objective for dodge-and-recovery learning.

The action-value~\eqref{eq:nominal_sav} satisfies the self-consistency relation
\begin{equation}\label{eq:sav_self_consistency}
\begin{aligned}
Q_{\mathrm{SA}}^\pi(s,a)=
\begin{cases}
 1, & s\in\mathcal R,\\
 0, & s\in\mathcal F,\\
 \gamma\,\mathbb E\!\left[
 Q_{\mathrm{SA}}^\pi(s',\pi(o'(s')))\mid s,a
 \right], & \text{o/w},
\end{cases}
\end{aligned}
\end{equation}
where $s'$ is the next state and $o'(s')$ denotes the corresponding realized actor observation represented with the state. 
The policy therefore acts only on its observation, although the value functions are defined on the full environment state.
This relation assigns recovered states value one and failed states value zero, while evaluating continuing states, $\mathcal C=\calS_{\rm{safe}}\setminus\calR$, through their discounted future action-values. 
The task objective is
\begin{equation}\label{eq:sav_policy_objective}
 \max_\theta\;
 \mathbb E_{s_0\sim\rho_0}
 \left[Q_{\mathrm{SA}}^{\pi_\theta}
 \bigl(s_0,\pi_\theta(o_0)\bigr)\right],
\end{equation}
where $\rho_0$ is the initialization distribution.

%%%%%%%%%%%%%%%%%%%%%%%%%%%%%%%%%%%%%%%%%%%%%%%%%%%%%%%%%%%%%%%
%%%%%%%%%%%%%%%%%%%%%%%%%%%%%%%%%%%%%%%%%%%%%%%%%%%%%%%%%%%%%%%
%%%%%%%%%%%%%%%%%%%%%%%%%%%%%%%%%%%%%%%%%%%%%%%%%%%%%%%%%%%%%%%
\section{Learning a Vision-Based Whole-Body Policy}\label{sec:sav}

We learn a vision-based whole-body policy for the complete dodge-and-recover maneuver from glove-depth observations and safe-arrival outcomes, without prescribing defensive trajectories, as shown in Fig.~\ref{fig:framework}. 
Inspired by progressive boxing training~\cite{englandboxing_handbook}, we propose a curriculum-based training framework that introduces shorter punch approach times as the policy’s safe-arrival performance improves.

\subsection{Whole-Body Control from Glove Depth}\label{subsec:depth}
The humanoid's only view of the attacker is the depth of its two red boxing gloves, seen from an egocentric camera (Fig.~\ref{fig:framework}(a)). 
Gloves are segmented by color, and their depths are pooled into a coarse $16\times 9$ grid with the nearest glove depth in each cell. 
Cells are normalized, with empty or out-of-range cells set to $1$. 
Both gloves share one image without left/right identity. 
The policy stacks four such frames from $0, 60, 160,$ and $360$ ms in the past, so the direction and closing rate of a glove are inferred. 
Together with four recent proprioceptive samples and the previous commands, this forms $o_t$. 

As Fig.~\ref{fig:framework}(b) shows, a frozen learned standing MLP, $\stand$, supplies nominal joint targets $\qbase_t$, with a trainable residual MLP producing $r_\theta(o_t) = \tanh f_\theta(o_t)$, giving our policy:
\begin{equation}\label{eq:visual_policy}
    \pi_\theta(o_t)=
    \operatorname{clip}_\calA
    \left(q_t^{\mathrm{base}}+0.30\,r_\theta(o_t)\right).
\end{equation}

\subsection{Punch Distribution and Time-to-Contact Curriculum}\label{subsec:curriculum}
Training covers four punches from an orthodox stance (Fig.~\ref{fig:framework}(c)), all aimed at the humanoid's head: left jab, right cross, left hook, and right hook.
We use glove trajectories from retargeted and original DuoBox motions~\cite{cen2025_ready_to_react}, together with punching recordings from the ACCAD motion-capture dataset~\cite{accad_mocap}.
Placing these motions at sampled positions and headings around the robot, and keeping only placements whose guard starts in view and whose path strikes the head, gives $4{,}848$ punch trajectories, with the four families sampled with equal probability. 
Both gloves count as obstacles through preparation, punch, and retraction.
Each episode contains one attack, replayed open-loop without tracking the moving G1.
For each punch trajectory, $\ttc$ is the time-to-contact (TTC), defined as the time available before a strike lands on the G1's head.
The outward punch motion is time-scaled to attain the reference contact time $\ttc$, while the retraction follows the source recording's speed. 

TTC constrains the defensive response more directly than punch speed alone. 
Inspired by progressively faster boxing drills, we begin with longer punch times to expose the learner to complete successes, whose outcomes provide positive safe-arrival signals (Fig.~\ref{fig:framework}(d)).
At stage $k$, each episode draws $\ttc\in[1.00-0.03k,\, 1.00]$ s, retaining slower attacks as difficulty increases.
Every $N_c$ transitions, the policy needs to achieve 80\% or higher safe arrivals in assessment cases at the current minimum TTC to advance the curriculum by one stage. 
We cap the curriculum at a minimum TTC of 0.49 s.

\subsection{Learning from Safe-Arrival Outcomes}\label{subsec:learning}
While the policy operates at 50 Hz, the simulator checks the safe set~\eqref{eq:safe_set} and the recovery set~\eqref{eq:arrival_set} at every 5 ms physics step (200 Hz) and records the first entry into either. 
The self-consistency relation~\eqref{eq:sav_self_consistency} then becomes the critic target.
For a transition from a continuing state to $s'$, the critic target is 
\begin{equation}\label{eq:sa_critic_target}
 y=\gamma\left[
 \mathbf1_{\mathcal R}(s')+
 \mathbf1_{\mathcal C}(s')
 \min_{j=1,2}\bar Q_j(o^{\mathrm c\prime},\tilde a')
 \right],
\end{equation}
where $\bar Q_j$ are target critics with privileged simulator observation $o_t^c$ that adds clean glove depth, true glove positions and velocities, $b_{\rm{ret}}$, $z_{\rm{pel}}$, and foot contacts. 
The actor uses only $o_t$ provided from onboard sensors.
$\tilde a'$ is the smoothed next command from the target policy.
With $\gamma=0.99$, next-step recovery yields $\gamma$, failure yields $0$, and a continuing state bootstraps.
There is no reward for extra clearance or for reducing stance error. 
The humanoid either evades and recovers, or the episode earns nothing.
We fit two sigmoid-output critics $Q_{1,2}$ by Huber loss and twin-critic target smoothing~\cite{td3}.

On continuing replay states $\mathcal B_{\mathcal C}$, the actor maximizes the pessimistic critic with a small residual penalty with $\lambda=0.025$, normalized for 29 joints:
\begin{equation}\label{eq:actor_loss}
    \mathcal L_\pi(\theta) = \mathbb E_{\mathcal B_{\mathcal C}}\Big[-\min_{j=1,2} Q_j\big(\obsC_t,\res(o_t)\big) + \tfrac{\lambda}{29}\big\|r_\theta(o_t)\big\|_2^2\Big]. 
\end{equation}
Actor updates begin after the first collected arrival. 
Collection stops $3$~s after full glove retraction if recovery is incomplete. 
Safe truncated transitions retain their bootstrap term in~\eqref{eq:sa_critic_target}.

For deployment robustness, training randomizes visual delay ($40$--$80$\,ms), depth bias, noise, cell dropout and frame loss, proprioceptive noise and encoder bias, actuation delay, foot friction, torso center of mass, and random pushes.
We train with $1{,}024$ parallel MuJoCo Warp environments in \texttt{mjlab}~\cite{zakka2026mjlablightweightframeworkgpuaccelerated}, within six hours on one NVIDIA L40S GPU.

%%%%%%%%%%%%%%%%%%%%%%%%%%%%%%%%%%%%%%%%%%%%%%%%%%%%%%%%%%%%%%%
%%%%%%%%%%%%%%%%%%%%%%%%%%%%%%%%%%%%%%%%%%%%%%%%%%%%%%%%%%%%%%%
%%%%%%%%%%%%%%%%%%%%%%%%%%%%%%%%%%%%%%%%%%%%%%%%%%%%%%%%%%%%%%%
\section{Simulation Experiments}\label{sec:sim}

\begin{table*}[t]
  \centering
  \footnotesize
  \caption{Simulation experiment results: (i) training-matched TTCs; (ii) hardware-matched TTCs. $N=2{,}000$ episodes per row.
  }
  \label{tab:sim_results}
  \begin{tabular*}{\textwidth}{@{\extracolsep{\fill}}clrrrrrrrr@{}}
    \toprule
    & & \multicolumn{2}{c}{\textbf{Safe-Arrival (\%)}} & \textbf{Safe w/o Arrival}
      & \multicolumn{4}{c}{\textbf{First Failure by 10~s (\%)}} & \textbf{Recovery lag} \\
    \cmidrule(lr){3-4}\cmidrule(lr){6-9}
    & \textbf{Method} & \textbf{3~s} & \textbf{10~s} & \raisebox{0.8ex}[0pt][0pt]{\textbf{by 10~s (\%)}} & \textbf{Clearance} & \textbf{Self-Coll.} & \textbf{Joint Limit} & \textbf{Fall} & \raisebox{0.8ex}[0pt][0pt]{\textbf{mean (ms)}} \\
    \midrule
    \multirow{5}{*}{\shortstack{(i)}}
      & PAC-MAN                        & 0.00 & 0.00 & 14.75 & 11.95 & 61.45 & 11.80 & 0.05 & N/A \\
      & PAC-MAN + OSS  & 24.60 & 29.15 & 2.60 & 11.95 & 47.20 & 9.05 & 0.05 & 1731.10 \\
      & Penalty residual               & 0.00 & 0.00 & 52.40 & 9.85 & 20.20 & 17.55 & 0.00 & N/A \\
      & Penalty + OSS  & 51.85 & 62.45 & 13.10 & 10.80 & 9.75 & 3.90 & 0.00 & 1299.4 \\
      & \textbf{Ours (deployed)}                & \textbf{96.75} & \textbf{96.75} & \textbf{0.00} & \textbf{3.05} & \textbf{0.20} & \textbf{0.00} & \textbf{0.00} & \textbf{11.1} \\
    \midrule
    (ii) & \textbf{Ours (deployed)}      & \textbf{78.85} & \textbf{78.85}
      & \textbf{0.00} & \textbf{21.10} & \textbf{0.05}
      & \textbf{0.00} & \textbf{0.00} & \textbf{9.2} \\
    \bottomrule
  \end{tabular*}
\end{table*}

\textbf{Baselines.}
We evaluate two baseline methods, each with and without an oracle stand switch (OSS), which switches from the punch-avoid policy to the frozen standing policy $\stand$ after the punch is retracted, yielding four baseline policies. 
All methods are vision-based and learn a residual MLP $r_\theta$ with the same curriculum, policy observations, episode rules, and action limits as our method.

The \emph{PAC-MAN} framework from~\citet{yang2026pacman} is adapted to our problem setting. 
We retain their RL algorithm and adversarial motion prior over dodging and leaping motions. 
We adapt PAC-MAN’s control barrier functions (CBFs) to protect the robot’s head by considering the worst case across both gloves at each control step. 
Link-CBF penalizes the largest violation of the head-clearance condition, and Joint-CBF computes its correction cost for the glove with the smallest geometric safety margin. 
The threshold for penalizing self-collision was lowered to any positive contact force.

The \emph{penalty residual} baseline trains $r_\theta$ using soft actor-critic (SAC)~\citep{pmlr-v80-haarnoja18b}. 
The policy penalizes entering the failure set $\mathcal{F}$ by assigning a $-\lambda$ reward, and receives a reward of $1$ on first entering the recovery set $\mathcal{R}$. 
For the two SAC variants in Table~\ref{tab:sim_results}(i), we use $\lambda=0.3$. 

\textbf{Tasks.} 
The main simulation evaluation consists of a $2{,}000$-episode single-punch panel.
For the \textit{training-matched} panel, we sample $100$ distinct placements per family uniformly without replacement from the punch distribution (Sec.~\ref{subsec:curriculum}) and replay each at $\ttc\in\{0.49,\,0.55,\,0.70,\,0.85,\,1.00\}$~s.

\textbf{Training-matched results.}
Table~\ref{tab:sim_results}(i) reports safe-arrival rates at $3$ and $10$~s after full glove retraction.
Trials that avoid $\calF$ but do not reach $\calR$ by $10$~s are recorded as safe without arrival, and first failures use the same $10$~s deadline.
Recovery lag is measured from full retraction and averaged over trials arriving by $10$~s.
The standing policy, $\stand$, results in clearance breaches in every trial, confirming that the punches require active evasion.

Our policy achieves $96.75$\% safe arrival, with all successful trials recovering within $3$~s and without an oracle switch.
To support recovery following the baselines' evasive responses, we also evaluate the baselines with OSS.
This raises their $10$~s safe-arrival rates from $0$\% to $29.15$\% for PAC-MAN and $62.45$\% for the penalty residual, showing that the OSS can complete recovery from many of the states reached during evasion.

However, recovery with OSS remains substantially slower than with our policy.
Among successful trials, our policy's mean recovery lag is $11.1$~ms, compared with $1{,}731.1$~ms for PAC-MAN with OSS and $1{,}299.4$~ms for the penalty residual with OSS.
This is because rapid stance recovery is explicitly favored by the safe-arrival value, as discounting assigns greater credit to earlier successful completion.

We use strict failure criteria, counting any detected self-collision or mechanical-limit violation as failure.
OSS also does not eliminate failures before recovery: any self-collision or mechanical-limit violation before recovery still disqualifies the maneuver.
Specifically, switching to the standing policy can still result in self-collision or joint-limit violations before recovery, falling short of the full safe-arrival criterion. 
For example, self-collision remains the failure in $47.20$\% of PAC-MAN trials even with OSS.
For our policy, these strict conditions enter the safe-arrival objective through the success criterion itself: any failure before recovery gives zero return, without a separately weighted failure penalty. 

%%%%%%%%%%%%%%%%%%%%%%%%%%%%%%%%%%%%%%%%%%%%%%%%%%%%%%%%%%%%%%%
%%%%%%%%%%%%%%%%%%%%%%%%%%%%%%%%%%%%%%%%%%%%%%%%%%%%%%%%%%%%%%%
%%%%%%%%%%%%%%%%%%%%%%%%%%%%%%%%%%%%%%%%%%%%%%%%%%%%%%%%%%%%%%%
\section{Real-World Experiments}\label{sec:hard}

\textbf{Setup and scoring.}
We deployed the same policy $\res$ on a Unitree G1 at $50$~Hz, using onboard proprioception and glove depth from a head-mounted ZED Mini camera. 
Participants threw 25 punches in total, consisting of left jabs and right crosses, at self-selected times. 
The policy ran continuously across successive punches, without per-punch resets, punch or retraction cues, or switching to standing-only control. 

Since pelvis height and base linear velocity were unavailable, we assessed stance recovery from video evidence. 
Recovery was the first near-upright pose after full glove retraction that persisted for $0.5$~s without a large visible correction. 
Recovery lag was measured from full retraction to the start of this hold. 
We estimated projected TTCs for $24$ of the $25$ punches from $30$~fps videos, from sustained outward glove motion to the first overlap with the pre-launch head silhouette. 
The median was $0.47$~s (interquartile range: $0.43$--$0.53$~s).

\begin{table}[ht]
\centering\small
\caption{Hardware experiment results}
\label{tab:hard_results}
\renewcommand{\arraystretch}{1.25}
\begin{tabular}{@{}lrrr@{}}
\hline
& Jab & Cross & \textbf{Total} \\
\hline
Attempted Punches & 14 & 11 & \textbf{25} \\
\textbf{Safe-Arrival} & 11 & 8 & \textbf{19} \\
\textbf{Clearance Failure} & 3 & 1 & \textbf{4} \\
\textbf{Fall} & 0 & 2 & \textbf{2} \\
\hline
Median recovery (s) & 0.67 & 0.32 & 0.47 \\
Median projected $\ttc$ (s) & 0.50 & 0.45 & 0.47 \\
\hline
\end{tabular}
\par\vspace{2pt}
\begin{minipage}{.96\columnwidth}\footnotesize
\end{minipage}
\end{table}

\textbf{Hardware results.}
Of $25$ punches, $19$ resulted in safe-arrival ($76$\%), $4$ in clearance failure ($16$\%), and $2$ in falls ($8$\%) (Table~\ref{tab:hard_results}).
Among the $19$ successes, $18$ recovered within $3$~s of full withdrawal and all recovered within $10$~s.
Median recovery lag was $0.47$~s (interquartile range: $0.25$--$0.80$~s), with a maximum of $3.6$~s. 
Fig.~\ref{fig:overview}(d) shows nine consecutive punches.
Throughout the real-world trials, the G1 remained in stance with gloves in view and during body feints, and reacted only as a glove approached.
This shows that our policy does not preemptively act in anticipation of a punch. 

\textbf{Simulation at hardware TTCs.}
After the hardware trials, we evaluated the unchanged deployed policy on the $2{,}000$-episode \textit{hardware-matched} panel (Table~\ref{tab:sim_results}(ii)), matching the empirical TTC frequencies while retaining $500$ episodes per punch family.\footnote{\label{fn:hardware_ttc}
Rounded TTCs in seconds (hardware/simulation counts):
$0.37$ ($3$/$250$), $0.40$ ($1$/$83$), $0.43$ ($4$/$333$), $0.47$ ($5$/$417$), $0.50$ ($3$/$250$), $0.53$ ($3$/$250$), $0.63$ ($2$/$167$), $0.70$ ($1$/$84$), $0.80$ ($1$/$83$), $0.97$ ($1$/$83$).}
The policy achieved a safe-arrival rate of $78.85$\% overall ($1{,}577/2{,}000$) and $75.9$\% for jabs and crosses ($759$/$1{,}000$), both close to the hardware rate of $76$\%. 
The near-identical success rates for jabs and crosses highlight the consistency of the policy’s aggregate performance across simulation and hardware under comparable punch TTCs.

%%%%%%%%%%%%%%%%%%%%%%%%%%%%%%%%%%%%%%%%%%%%%%%%%%%%%%%%%%%%%%%
%%%%%%%%%%%%%%%%%%%%%%%%%%%%%%%%%%%%%%%%%%%%%%%%%%%%%%%%%%%%%%%
%%%%%%%%%%%%%%%%%%%%%%%%%%%%%%%%%%%%%%%%%%%%%%%%%%%%%%%%%%%%%%%
\section{Conclusion}\label{sec:conclusion}
We present a vision-based framework that treats humanoid punch evasion and rapid stance recovery as a single safe-arrival task, rewarding recovery completion without safety violation and favoring earlier completion. 
Trained with a time-to-contact curriculum, the whole-body policy uses proprioception and egocentric glove depth to learn evasive maneuvers and rapid recovery to a stable stance without prescribed motion priors. 
In simulation, the policy achieves a $96.8$\% safe-arrival rate with an average recovery lag of 11 ms after glove retraction on successful trials, outperforming the motion-prior and penalty-based baselines in both task completion and recovery speed. 
Zero-shot deployment on a Unitree G1 successfully completed 19 of 25 human-thrown punch trials while operating continuously without per-punch resets, with success rates closely matching simulation. 
These results demonstrate the efficacy of our safe-arrival formulation in enabling reactive humanoid boxing defense.
Extending perception to full opponent views and training against adaptive opponents are natural next steps.

%%%%%%%%%%%%%%%%%%%%%%%%%%%%%%%%%%%%%%%%%%%%%%%%%%%%%%%%%%%%%%%
%%%%%%%%%%%%%%%%%%%%%%%%%%%%%%%%%%%%%%%%%%%%%%%%%%%%%%%%%%%%%%%
%%%%%%%%%%%%%%%%%%%%%%%%%%%%%%%%%%%%%%%%%%%%%%%%%%%%%%%%%%%%%%%
\section*{Acknowledgments}
We thank Lizhi (Gary) Yang at Caltech for help with the experimental setup and Juho Bae at MIT for videography.

\bibliographystyle{plainnat}
\bibliography{references}

\end{document}